\documentclass[11pt]{article}
\usepackage[T1]{fontenc}
\usepackage{lmodern,amsmath,amssymb,amsthm,booktabs,array,geometry}
\usepackage[colorlinks=true,allcolors=blue]{hyperref}
\ifdefined\pdfinfoomitdate \pdfinfoomitdate=1 \fi
\ifdefined\pdftrailerid \pdftrailerid{} \fi
\ifdefined\pdfsuppressptexinfo \pdfsuppressptexinfo=-1 \fi
\newtheorem{theorem}{Theorem}
\newcounter{proofcode}
\newcommand{\proofref}[1]{\stepcounter{proofcode}\allowbreak\textsuperscript{\normalfont\,[P\arabic{proofcode}]}\allowbreak}
\newcommand{\leanlink}[1]{\proofref{#1}}

\title{Topology Is All You Need in Latent Spaces\\[3pt]\large Exact Predictive Shape from Hamiltonian Rollouts to Zeta Arithmetic}
\author{%
Teerth Sharma\\
{\small Independent Researcher}
\and
Aman Bhardwaj\\
{\small Independent Researcher}%
}
\hypersetup{pdftitle={Topology Is All You Need in Latent Spaces},pdfauthor={Teerth Sharma and Aman Bhardwaj}}
\date{}
\begin{document}
\maketitle
\begin{abstract}
A predictor can get every observed future right and still forget
which way the system moved. We show this for a sampled Hamiltonian rotor,
then ask what a latent state must keep to answer a specified family of
future tests. This is the problem facing a joint-embedding predictive
architecture (JEPA) in joint-embedding self-supervised learning (JSSL).
For a finite controlled Markov model, a row-space construction
gives exact predictive coordinates. On a compact state set, every continuous,
minimal, exact realization into a Hausdorff latent has the same reachable
topology, although its distances may differ. We then give sharp costs for merging incompatible
homotopy classes and for retaining physical structure under joint sensor and
memory budgets. An independent arithmetic example recovers prime gaps from
the Betti profile of a divisibility graph; its exact finite decoder requires
no hypothesis on zeta zeros. Lean checks the core constructions and bounds.
The results concern exact task sufficiency, not the performance of a trained
model.
\end{abstract}

\section{A perfect Markov predictor that forgets Hamiltonian winding}
Consider the free rotor on $T^*S^1$, with $q$ taken modulo $2\pi$
and $H(q,p)=p^2/2$. Hamilton's equations give
$(q(t),p(t))=(q_0+tp\bmod 2\pi,p)$.
At $p=+1$ and $p=-1$ the energy is the same. If the observation at
step $n$ is the position at time $n\pi$, the two initial conditions
give the same observation at every step:
\begin{equation}
q_0+n\pi=q_0-n\pi\pmod{2\pi}.
\label{eq:rotor-alias}
\end{equation}
The observed process is exactly Markov: it alternates between two
antipodes. But after two observed steps one underlying path has
winding $+1$ and the other $-1$. Knowing the energy, the exact
projected dynamics, and the entire coarse history leaves the direction
undetermined. A single observation half a step after $q_0$ separates
the paths: its displacement is $+\pi/2$ or $-\pi/2$.

The real circle calculation can be checked directly using the lifted
paths, whose displacements are exactly one period with opposite signs.
The finite version on $\mathbb Z/4\mathbb Z$ turns the midpoint observation
into an explicit decoder, valid for either direction and every start.
\proofref{ContinuousRotor.lifted\_hamilton\_equations}
\proofref{ContinuousRotor.coarse\_alias}
\proofref{ContinuousRotor.equal\_energy\_opposite\_turns}
\proofref{ContinuousRotor.midpoint\_separates}
\proofref{ContinuousRotor.no\_direction\_decoder}
\proofref{HalfTurnAlias.one\_midpoint\_decodes\_exactly}

\subsection{The exact invariant of a sampling stride}
The midpoint repair extends beyond the two-direction example.
In an $m$-phase rotor, let $q,p\in\mathbb Z/m\mathbb Z$ and
sample with stride $k$. Its observed history is $q+nkp$. At a
fixed $q$, two entire histories are identical exactly when
$kp=kp'$. Thus infinite data at that sampling stride need not
recover $p$: what survives is the residue $kp$. If a second
stride $\ell$ and coefficients $a,b$ satisfy $ak+b\ell=1$
in the ring, the initial phase and one sample at each stride
suffice, with decoder
\[
p=a(q_k-q)+b(q_\ell-q).
\]
This gives a constructive way to change the observations rather
than merely penalize a latent for missing an invisible mark.
\proofref{StrideObservability.uniform\_history\_iff}
\proofref{StrideObservability.one\_snapshot\_per\_stride}

\subsection{The missing term in the reduced Hamiltonian}
Let $V,W$ be symplectic vector spaces, $R:V\to W$ a linear
readout, and $B:W\to V$ its symplectic adjoint lifting, with
$RB=I$. Specifically the pairings obey
$\omega_W(Rv,w)=\omega_V(v,Bw)$ and the corresponding identity in
the other argument. Let $A$ be a linear Hamiltonian generator on
$V$, so $\omega_V(Au,v)+\omega_V(u,Av)=0$.
The reduced matrix $A_r=RAB$ obeys the same skew identity on $W$
\emph{without} assuming that the observed evolution closes.
Indeed, the reduced pairing equation is just the fine pairing
equation applied to $Bu,Bv$. For a trajectory $\dot z=Az$,
\[
\frac{d}{dt}Rz=A_r Rz+
\underbrace{RA(I-BR)z}_{\text{hidden-to-observed coupling}}.
\]
Here the algebraic identity holds pointwise even without an ODE.
Exact closure for every $z$ holds if and only if the extra term
vanishes identically, equivalently $A\ker R\subseteq\ker R$.
The check separates two claims: a model can have the right
Hamiltonian form and still fail to be the dynamics of the actual
readout. This uses the adjoint condition of symplectic projection
(see Peng and Mohseni~\cite{peng2016symplectic});
a generic learned encoder is not assumed to meet it.
\proofref{SymplecticLeakage.reduced\_skew\_without\_closure}
\proofref{SymplecticLeakage.projected\_generator\_leakage}
\proofref{SymplecticLeakage.exact\_iff\_kernel\_invariant}

\subsection{What \texorpdfstring{$P=BQR$}{P = BQR} can and cannot mean}
Use column-state linear maps: $P:V\to V$ is a fine update,
$R:V\to W$ reads the coarse state, $B:W\to V$ lifts it with $RB=I$,
and $Q:W\to W$ is the candidate coarse update.
The autonomous coarse law is $RP=QR$. It holds for the unique
candidate $Q=RPB$ exactly when $P\ker R\subseteq\ker R$.
For finite Markov distributions and a partition readout, the
intertwining equation is the strong lumpability criterion of Kemeny and Snell~\cite{kemeny1976finite}.
It certifies the coarse law, not a downstream mark.

By contrast, the literal full-state equation $P=BQR$ sends every
element of $\ker R$ to zero. If $P$ is injective, as a deterministic
Hamiltonian time map is on its domain, then $R$ must be injective.
This is not a shortcut to a smaller exact representation. What is
available under coarse closure is the exact reconstruction
\[
P=BQR+(I-BR)P ,
\qquad R(I-BR)P=0.
\]
The readout does not see the residual. Removing it is a further
assumption and in particular is incompatible with an injective
fine update and a noninjective readout.
\proofref{BQR.closed\_iff\_kernel\_invariant}
\proofref{BQR.quotient\_transition\_unique}
\proofref{BQR.literal\_injective\_readout}
\proofref{BQR.closed\_reconstruction\_plus\_residual}
\proofref{BQR.residual\_in\_kernel}

\paragraph{Why a Markov generator is not a Hamiltonian generator.}
For a finite continuous-time Markov rate matrix $L$, off-diagonal
entries are nonnegative and rows sum to zero. If for positive
weights $\pi_i$ it were skew-adjoint on the weighted space of
observables, then $\pi_i L_{ij}=-\pi_j L_{ji}$.
Both products are nonnegative for $i\ne j$, so they vanish,
and the row-sum condition then forces $L=0$. Thus there is no
nontrivial finite continuous-time stochastic generator of this
skew-adjoint kind. This does not rule out a discrete stochastic
permutation, such as the observed two-cycle above, or a stochastic
projection of a larger conservative dynamics.
\proofref{ProjectedConservation.weighted\_skew\_markov\_generator\_zero}

\paragraph{Relation to Hamiltonian JEPA.}
LeHami (Yalovetzky, Balestriero and LeCun)~\cite{yalovetzky2026lehami} uses a symplectic rollout step and estimates
momentum by differencing observed position latents.
Its no-merging guarantee concerns distinct \emph{initial latent
states}. Our obstruction precedes the rollout: if two physical
paths give identical inputs to the encoder, any fixed
difference stencil gives the same result on both, even if
the stencil is antisymmetric. The one-midpoint construction
shows what an extra measurement can change. This is a limitation
of an observation regime, not a reported failure on LeHami's
datasets. HamJEPA~\cite{alvarez2026hamjepa}
also separates the predictor's phase-space geometry from the
regularization of the encoder.

\paragraph{Which structure?} A homeomorphism and a symplectic
conjugacy are not the same certificate. The reported exotic
four-sphere constructions make the smooth/topological distinction
concrete; the separate
OpenAI~\cite{openai2026exotic}
and Alp\"oge/Claude~\cite{alpoge2026exotic}
formal developments are compared in
Sutherland's verification~\cite{sutherland2026verification}.
For open Euclidean four-space the relevant older precedent is
Gompf's Stein exotic $\mathbb{R}^4$ constructions~\cite{gompf1998stein}. These are different results.
They are motivation to say what structure an observation can see,
not evidence of exotic smoothing in a learned latent space.
None is imported into our finite theorems.

For a candidate representation with declared linear fine dynamics,
the direct test is to check the coupling on a basis of $\ker R$,
and then independently look for opposite task answers in the same
observation fibre. The rotor passes the first kind of test for its
coarse update but fails the second.

The rest of the paper studies what must be observed or added once
a task makes those hidden distinctions matter. Exact Hamiltonian
structure, coarse Markov closure, and exact decoding are distinct
requirements, not three names for the same property.

\section{From Hamiltonian rollout to a task-bearing Markov world}
\label{sec:markov}
Equation~\eqref{eq:rotor-alias} shows the distinction we need: the fine rollout may be
Hamiltonian while its observed trajectory is Markov and
forgets a physical mark. The two descriptions are not opposites.
The question is which information the update state is sufficient
for, and which further structure the update is required to preserve.

\begin{theorem}[Markov recursion does not imply Hamiltonian structure]
For a deterministic recurrent predictor $z_{t+1}=F_{a_t}(z_t)$ on
a finite latent set, the transition kernel at action $a$ is
$K_a(z,y)=\mathbf 1_{\{y=F_a(z)\}}$. It is stochastic and, given
the state and action, independent of earlier states. This class
contains exact noninjective resets. Such a reset cannot be a
Hamiltonian time map on a phase space faithfully represented by
its latent states.
\end{theorem}
\begin{proof}
For fixed $a,z$ exactly one $y$ has weight one, so the rows
normalize. Two histories ending at the same $z$ give the same
next state and, by induction, the same future for any common
action word. For the reset example use the two states $0,1$
and $F(0)=F(1)=0$. A Hamiltonian flow, wherever it defines a
time map, has a reverse flow; its time map is injective.
Any faithful conjugation preserves injectivity. The reset
therefore fails a necessary condition. In the other direction,
an autonomous Hamiltonian time map is a deterministic update
and determines a point-mass Markov kernel.
\end{proof}
\leanlink{MarkovBoundary.kernel\_normalized}
\leanlink{MarkovBoundary.same\_current\_same\_future}
\leanlink{MarkovBoundary.exact\_reset\_recurrence}

This theorem concerns a recurrent, sufficient state, not the name
of the training objective. A static masked-view predictor such as
I-JEPA~\cite{assran2023ijepa} is not thereby proved
to be a closed temporal Markov model; an action-conditioned
rollout such as V-JEPA 2-AC~\cite{assran2025vjepa2}
presents the relevant setting.
LeHami~\cite{yalovetzky2026lehami}
chooses a symplectic update to prevent merging of distinct
initialized latents. This is a useful extra constraint after
initialization and is compatible with the theorem. It does not
establish sufficiency of the history fed to the encoder.
For implementation context, the Topological ML Toolkit exposes
shape-of-data features to Rust and Python ML pipelines~\cite{sharma2026toolkit}.
Alcyone-W uses an exact watershed invariant, backed by separate Lean
libraries, as a fixed W-JEPA target~\cite{sharma2026alcyone}.

\begin{theorem}[A bare Markov world can omit the task]
There is a closed Markov latent whose update is predicted
exactly at every horizon but from which a declared physical mark
cannot be decoded, even with an arbitrary decoder.
\end{theorem}
\begin{proof}
Use the two-state reset above and encode both inputs into a
singleton. The singleton's unique update matches the encoded
fine update at every horizon. Let the task be the initial bit.
Its two values occur on the same code, so any function of that
code would have to return both true and false at the same input.
The claim is about task sufficiency, not the usefulness of all
Markov states. The later matched-trace result removes the need
to assume a constant encoder.
\end{proof}
\leanlink{MarkovBoundary.exact\_bare\_rollout}
\leanlink{MarkovBoundary.bare\_misses\_initial\_mark}
\leanlink{LatentProcessAlias.finite\_encoders\_nonconstant}
\leanlink{LatentProcessAlias.finite\_alias\_target\_impossible}

\section{Algorithm 1: construct the Markov prediction shape}
\label{sec:alg-shape}
A task enters through its tests: observable events, queries,
or interventions whose answers the state must retain. A set of
training examples supplies evidence about these tests; samples
do not by themselves prove that the tests distinguish all
relevant worlds. Equal test answers define the candidate
identifications. The topology comes from the reachable space
of those answers, with its product/subspace topology, rather
than an arbitrary distance assigned to coordinates.

\paragraph{Inputs and construction.}
For a finite stochastic model use a belief column $b\in\Delta^{n-1}$.
Each letter $t=(a,o)$ has a nonnegative matrix $T_t$:
entry $(i,j)$ is the probability of reaching $i$ and observing
$o$ from $j$ under $a$. For each action the sum over its outcome
matrices is column-stochastic. A word $w=t_1\cdots t_k$ has
probability $r_w b$, with $r_w=\mathbf1^\top T_{t_k}\cdots T_{t_1}$.
There is no hidden assumption that learned feature coordinates
are these probabilities; this is a finite exact construction
for a supplied model.

\begin{enumerate}
\item Start a row basis with $\mathbf1^\top$. Include any additional
linear task rows if the task requires their conditional
expectations. For ordinary word probabilities no extra rows
are needed.
\item For each admitted row $r$ and letter $t$, insert $rT_t$ if
linearly independent of the rows already kept. Repeat until
stable. Write $M$ for the matrix of retained rows. Record
coefficients $C_t$ and $u_t$ satisfying
$MT_t=C_tM$ and $\mathbf1^\top T_t=u_tM$.
\item Encode by $s=Mb$. On an observed letter with $u_t s>0$,
use
\begin{equation}
s=Mb,\qquad s'=\frac{C_t s}{u_t s},\qquad MT_t=C_tM.
\label{eq:row-compiler}
\end{equation}
Report the word or task query
by its row coordinates in the basis. Return no uniquely
determined conditional state at a zero-probability event.
\end{enumerate}

\begin{theorem}[Compilation, closure and topology]
The row procedure terminates after at most $n$ independent
insertions. Its fibers are exactly equality of all selected
future signatures, including the probabilities of every word
in the supplied letter alphabet. The resulting state evolves
exactly on positive-probability observations. If a competing
encoder is continuous and exact for those signatures on a
compact set of beliefs, into a Hausdorff latent, its reachable
latent maps continuously onto this predictive shape. If the
encoder is also minimal (its fibers equal the signature fibers),
that comparison is a homeomorphism.
\end{theorem}
\begin{proof}
Multiplying a test row on the right by $T_t$ prepends letter
$t$ to the test. Consequently the span of all future rows is
invariant under every such multiplication. Every inserted
row belongs to that span. At termination the basis contains
the seeds and is closed under all the multiplications, so,
by induction on the word length, it spans precisely the
future rows. The dimension bound is $n$. Equal codes are
therefore equivalent to equal future signatures:
\begin{equation}
Mb=Mb'\quad\Longleftrightarrow\quad
r_wb=r_wb'\text{ for every retained future test }w.
\label{eq:predictive-fibers}
\end{equation}
Here retained means the tests generated from the chosen seeds,
not just the basis elements. The same
argument in the state space computes the descending
intersection of the kernels, and stationarity at one stage
certifies all later stages.

For a positive-probability letter the physical belief update
is $b'=T_tb/(\mathbf1^\top T_tb)$. Multiplying by $M$ gives the
claimed formula. On the full probability signature this is
the coordinatewise identity
$p_{b'}(w)=p_b(tw)/p_b(t)$. It is continuous wherever
$p_b(t)>0$. Normalization at $p_b(t)=0$ cannot identify a
posterior from the joint law.

Finally, the signature map on the compact belief set and the
competing continuous encoder are continuous surjections
onto their reachable images. Those images are Hausdorff, so
both maps are quotient maps. Exactness says that the
encoder's fibers refine the signature fibers; this gives
the unique continuous comparison by descent through the
encoder. It too is a quotient since its composition with
the encoder is a quotient. Minimality adds the reverse
fiber implication, making the comparison a homeomorphism.
\end{proof}
\leanlink{WordDepth.finite\_depth}
\leanlink{MarkovTestShape.continuous\_on\_possible}
\leanlink{MarkovTestShape.bayes\_commutes}
\leanlink{MarkovTestShape.reachable\_closed}
\leanlink{LatentTopology.exact\_has\_quotient}
\leanlink{LatentTopology.minimal\_reachable}

The Lean development checks the insertion budget, exact fibers, basis
coordinates, normalized update, and the homeomorphism to the compiled
shape. The displayed procedure is pseudocode for a supplied model, not a
verified training system. The construction uses the test probabilities of predictive state representations~\cite{littman2002predictive}
and the equivalence-of-futures viewpoint of
causal states~\cite{shalizi2001computational}. Our question is
what this predictive equivalence forces a continuous latent to preserve.
\leanlink{RowCompiler.insertion\_budget}
\leanlink{RowCompiler.unfinished\_can\_insert}
\leanlink{RowCompiler.finished\_eq}
\leanlink{RowCompiler.fibers\_eq}
\leanlink{RowCompiler.compiled\_step}
\leanlink{RowCompiler.normalized\_update}
\leanlink{PredictiveShapeCertificate.exact\_compiled\_shape}
\leanlink{PredictiveShapeCertificate.minimal\_compiled\_shape}

\paragraph{A diagnostic for a trained model.}
Choose a declared set of held-out tests not all reducible to
the training target. If two contexts have the same code yet
some scalar test differs by $\Delta$, their absolute prediction
errors on that test sum to at least $\Delta$, by the triangle
inequality about their common decoded value. Thus uniform
error below $\Delta/2$ excludes that merger. A mere small
average loss, a noncollapse statistic, or exact success on a
nonseparating test family does not. A homeomorphic coordinate
change can arbitrarily rescale distances without changing exact
predictions, and a nuisance feature can change the topology of
the whole code without changing any of the tests.
\leanlink{CoordinateFreedom.collision\_error}
\leanlink{CoordinateFreedom.conjugate\_exact}
\leanlink{CoordinateFreedom.scales\_are\_homeomorphisms}
\leanlink{CoordinateFreedom.nonminimal\_counterexample}

\section{Algorithm 2: decode prime gaps from a topological signature}
\label{sec:alg-prime}
We next make the observation-to-invariant-to-decoder pipeline
exact in a different domain. This is a mathematically specified
test case, not an assertion that a JEPA manifold contains
number-theoretic primes.

\paragraph{Inputs and construction.}
On vertices $1,\ldots,N$, put a directed edge $m\to n$ iff
$m<n$, $m\mid n$, and there is no intermediate divisor
between them in divisibility order. View this as a graph with
no filled faces. The edges can be defined by this order relation,
without a primality oracle in the definition. In a field $K$
let $B(N)$ be the first Betti number of the graph. Given the full
Betti profile $B(1),\ldots,B(N)$, compute
\begin{equation}
\widehat\pi(n)=B(n)+(n-1)
       -\sum_{m=2}^{n}\widehat\pi(\lfloor n/m\rfloor),
\qquad \widehat\pi(1)=0.
\label{eq:betti-recursion}
\end{equation}
Memoization is optional for correctness. Recover the primes by
the unit jumps of $\widehat\pi$, and gaps by subtracting
consecutive jump indices.

\begin{theorem}[Divisor graph inversion]
These counts and gaps are exact for the graph above. To compute
a single count at $n$, only Betti values at floor quotients of
$n$ are needed, and a depth $d$ with $n<2^d$ suffices. Recovering
all primes and gaps up to $N$ requires every count $\pi(n)$, $n\le N$,
and hence the full Betti profile through $N$.
This is a recursion-depth bound, not a claim about runtime or
about predicting gaps beyond the supplied graph data.
\end{theorem}
\begin{proof}
A cover has ratio $p=n/m$ prime: a proper divisor of a composite
ratio would produce an intermediate vertex, and a prime ratio
has none. The graph is connected since every vertex above one can
strip a prime divisor and eventually reach one. The edge boundary
matrix has rank $N-1$: its image has coordinate sum zero and
contains each $e_v-e_1$ by summing signed incidence columns along
a path. With no $2$-faces, $B(N)=|E_N|-N+1$.

An edge out of $m$ corresponds bijectively to a prime at most
$\lfloor N/m\rfloor$. Summing by source gives
\begin{equation}
B(N)+(N-1)=\sum_{m=1}^N\pi(\lfloor N/m\rfloor).
\label{eq:betti-forward}
\end{equation}
The $m=1$ term is $\pi(N)$, giving \eqref{eq:betti-recursion}; every
other argument is smaller. Each recursive division at least
halves the argument, and iterated floor quotients of integers
satisfy $\lfloor\lfloor n/i\rfloor/j\rfloor
=\lfloor n/(ij)\rfloor$. This proves the stated input and depth
bounds. The unit jump at $n$ is exactly its prime indicator,
so neighboring jump indices give the consecutive prime gaps.
\end{proof}
\leanlink{DivisorGraph.edges\_are\_covers}
\leanlink{DivisorBetti.boundary\_image}
\leanlink{DivisorBetti.betti\_count}
\leanlink{DivisorBetti.decode\_count}
\leanlink{DivisorBetti.detected\_exact}
\leanlink{DivisorBetti.detects\_gaps}

For $N=6$ there are six cover edges and a single independent
cycle. The inversion gives
$\pi(6)=1+5-\pi(3)-\pi(2)-3\pi(1)=3$.
The jumps are at $2,3,5$, giving gaps $1,2$.
A raw Betti jump alone is not the prime indicator: adding $N$
adds one edge for every distinct prime divisor of $N$, so
the Betti increment is $\omega(N)-1$ and vanishes at prime
powers. The inverse separates that arithmetic aliasing.
\leanlink{DivisorBetti.betti\_increment}
\leanlink{DivisorBetti.flat\_iff\_prime\_power}

\paragraph{Why this algorithm belongs here.}
The two procedures answer the same design question in opposite
directions. In Algorithm 1 we start with the queries and compute
the finest distinctions their future tests demand, then retain
no more than those distinctions in a minimal code. In Algorithm 2
we start with a declared incidence structure and prove precisely
which query can be recovered from its compressed topological
signature. Neither procedure justifies matching a convenient
Betti number when the task-to-signature map is unspecified.
The arithmetic construction does not use analytic zeta functions
or claim a prime-gap forecast from zeros.

\section{From exact inversion to an RH-conditioned forecast envelope}
\label{sec:rh}
The incidence count in \eqref{eq:betti-forward} has two different
inversions: the recursive decoder \eqref{eq:betti-recursion}
and the following explicit functional. Set
$S(n)=B(n)+n-1$, and let $\mu$ be the arithmetic M\"obius function.
Then
\begin{equation}
 C_B(N):=\sum_{m\le N}\mu(m)S(\lfloor N/m\rfloor)=\pi(N).
 \label{eq:mobius}
\end{equation}
Indeed, substitute \eqref{eq:betti-forward}, regroup the double
sum by the product of the divisors, and use
$\sum_{m\mid k}\mu(m)=[k=1]$. The only surviving term is
$\pi(N)$. This inversion is exact for every $N\ge1$ and uses
no hypothesis on zeta zeros. A single count $\pi(N)$ needs $B$ only at
the floor quotients of $N$; recovering every prime and gap up to $N$ needs
$\pi(n)$ for every $n\le N$, hence the full Betti profile
$B(1),\ldots,B(N)$. Lean checks the signed floor-quotient inverse as well as the recursive decoder and the finite gap set.
\leanlink{MobiusDecoder.count\_eq\_primeCount}
\leanlink{DivisorBetti.decode\_count}
\leanlink{DivisorBetti.detects\_gaps}

\paragraph{First use of the zeta function: aggregate error.}
The classical von Koch implication~\cite{vonkoch1901}
of RH is $\pi(x)=\operatorname{Li}(x)+O(\sqrt{x}\log x)$.
Apply it to the right side of \eqref{eq:mobius}, not to an
arbitrary Betti sequence:
\begin{equation}
 \mathrm{RH}\quad\Longrightarrow\quad
 C_B(N)-\operatorname{Li}(N)=O(\sqrt N\log N).
 \label{eq:rh-count}
\end{equation}
This transfers a classical estimate to a specific graph measurement.
The Lean statement takes the von Koch implication as an explicit premise;
it does not import or independently verify the Alp\"oge--Claude announcement~\cite{alpoge2026announcement};
the finite result \eqref{eq:mobius} does not depend on it.
\leanlink{ZetaEnvelope.rh\_transfer}
In particular, \eqref{eq:rh-count} is not a point forecast of
the next gap. Its leading error bound can exceed the change
made by a single prime.

\paragraph{Observed topology adds measurement error.}
If $|\widehat B(q)-B(q)|\le\varepsilon_q$, define
$a_{Nq}=\sum_{m\le N:\lfloor N/m\rfloor=q}\mu(m)$.
Group equal floor quotients \emph{before} taking absolute
values. Then
\begin{equation}
 |C_{\widehat B}(N)-C_B(N)|
 \le E_N:=\sum_q |a_{Nq}|\varepsilon_q .
 \label{eq:betti-sensitivity}
\end{equation}
The triangle inequality proves the bound, and the box of
independent allowed errors attains it by choosing the signs of
the $a_{Nq}$. Actual graph measurements may impose
dependencies, so sharpness for the box need not imply
sharpness on the class of graphs. If $E_N<1/2$, rounding
recovers the exact integer count. This is a finite certificate
with a declared uncertainty model, not an RH prediction.

For any verified endpoint bounds $|C_B(x)-A(x)|\le e_x$ and
$|C_B(y)-A(y)|\le e_y$, it follows that
\begin{equation}
 A(y)-A(x)>e_x+e_y\quad\Longrightarrow\quad C_B(y)>C_B(x).
 \label{eq:interval-envelope}
\end{equation}
Use $A=\operatorname{Li}$ with certified constants in
\eqref{eq:rh-count} for an RH-conditioned existence
certificate in an interval. An asymptotic $O$-term with
unspecified constants cannot be turned into an instant
numerical certificate. Estimates from noisy Betti data can
add \eqref{eq:betti-sensitivity} to the endpoint error
budget. The formal error bound groups repeated quotients before
taking absolute values and certifies the unique rounded count below
the half-integer threshold.
\leanlink{GroupedDecoder.grouped\_error}
\leanlink{GroupedDecoder.certified\_prime\_count}
\leanlink{ZetaEnvelope.positive\_true\_increment}
\leanlink{ArithmeticTransfer.weighted\_error}
\leanlink{ArithmeticTransfer.weighted\_error\_attained}
\leanlink{ArithmeticTransfer.positive\_interval\_of\_envelope}

This is the same logic as the Markov construction: name the
observable, specify the signatures it cannot distinguish, and
certify the answer only when the separation exceeds the
observation error. The exact graph inverse and the conditional
analytic envelope serve different purposes.

\section{What exact prediction costs}
\label{sec:ladder}
The lead algorithms give a quotient and an inverse. They do
not price what is lost when a finite latent cannot realize
that quotient or has insufficient sensing. The next bounds quantify those two losses.

\subsection{Minimum loss under a topological capacity budget}
For a finite conflict graph $G$ with families indexed by a
common space and continuous normalized sphere-valued heads,
require different homotopy classes of replies on each edge.
With nonnegative family weights $w$, let
$D_k(G,w)$ be the least deletion weight that leaves a
$k$-colorable induced subgraph. If encodings are allowed only
$k$ homotopy classes in the decoder's domain, the exact minimum
over the stated free realization model is
\begin{equation}
 \inf_{\text{allowed codes and heads}}\sum_vw_v\ell_v
       =4D_k(G,w).
 \label{eq:weighted-deletion}
\end{equation}
Here $\ell_v$ is the maximum squared unit-sphere chord loss
over the incident queries and parameter values. Two families
encoded in one homotopy class give homotopic replies under a
shared head. A reply never antipodal to its target is
homotopic to it by normalized straight interpolation, so
incompatible replies at a shared color force squared loss
four on at least one endpoint. Delete the failing families.
Conversely, choose the optimal deletion and give surviving
families one separate sheet per color; each edge-head can
then realize both surviving targets. This attainment permits
independently realizable families and freely chosen continuous
heads. For a fixed architecture or overlapping constraints
only the lower bound is automatic.
\leanlink{Capacity.cost\_lower}
\leanlink{Capacity.cost\_upper}
\leanlink{Capacity.chord\_homotopic}

\paragraph{Sampled risk is a different minimum certificate.}
Uniform and sampled loss need different certificates. For each
family $v$ fix sample weights $\mu_{vj}\ge0$ and measured residual
bounds $q_{vj}\ge0$, and set $R_v=\sum_j\mu_{vj}q_{vj}^2$. The
certificate needs three explicit hypotheses.
(i)~\emph{Envelope:} on every incident endpoint query and at every
parameter $t$, the chord residual satisfies
$\|\text{reply}(t)-\text{target}(t)\|\le q_{vj}+\Delta_{vj}(t)$ for
each $j$; an $L_v$-Lipschitz residual sampled at $t_{vj}$ gives
$\Delta_{vj}(t)=L_vd(t,t_{vj})$.
(ii)~\emph{Coverage:} on every incident query and at every $t$,
$\tau_v\le\sum_j\mu_{vj}[2-\Delta_{vj}(t)]_+^2$.
(iii)~\emph{Nonnegativity:} $\mu,q\ge0$ and $w\ge0$.
Under (i)--(iii), $R_v<\tau_v$ keeps every residual of $v$ below the
antipodal value $2$, so its replies are homotopic to their targets, and
the coloring argument gives
\begin{equation}
 \sum_v w_v R_v\ge D_k(G,w\tau).
 \label{eq:sampled-deletion}
\end{equation}
The sampled $R_v$ is a measured envelope over those queries, not an
unqualified training loss. Without coverage and a valid envelope,
a phase map can put its discrepancy between all the samples.
\leanlink{Capacity.sampled\_homotopy}
\leanlink{Capacity.sampled\_capacity}

\paragraph{A zeta-phase stress test for capacity.}
This is independent of the arithmetic inverse
\eqref{eq:mobius}. \emph{Domain and targets.} Fix one zero $\rho$
of $\zeta$ (the trivial zero $-2$ suffices) and a circle $A$ around
$\rho$ bounding a closed disk that contains no other zero and not
the pole at $1$. The phase $\varphi=\zeta/|\zeta|:A\to S^1$ has degree
equal to the multiplicity of $\rho$ by the argument principle, so
$\varphi$ is not null-homotopic.
\emph{Graph.} Assume the supplied no-five-coloring
theorem~\cite{openai2026fivecolor} for the Euclidean unit-distance
graph. Compactness gives a finite witness; take a vertex-minimal
induced witness $H$. Then $\chi(H)=6$ and $\chi(H-v)=5$ for every
vertex $v$ (remove one vertex, then add it back with one new color).
This does not determine the plane's exact chromatic number. Let $J$
be the join of $m\ge1$ copies of $H$, so $\chi(J)=6m$; $J$ need not be
planar or a unit-distance graph.
\emph{Queries.} On every edge $xy$ of $J$ pose the targets
$a_{xy}=\varphi$ and $b_{xy}\equiv1$, which are not homotopic, so $J$
is the conflict graph of \eqref{eq:weighted-deletion}.
\emph{Cost.} For unit weights and $5m\le k\le6m$, $D_k(J)=6m-k$:
deleting $U_i$ from copy $i$ leaves chromatic number at least
$6-|U_i|$, and the join adds chromatic numbers, so at least $6m-k$
deletions are needed; deleting one vertex from each of $6m-k\le m$
copies attains it. Hence \eqref{eq:weighted-deletion} gives minimum
loss $4(6m-k)$ in the stated free realization model.
The zeta function enters only through one nonzero winding number;
any map of nonzero degree would do. No input on the location,
simplicity or number of distinct zeros is used; in particular
neither RH nor the distinct-zero result~\cite{alpoge2026zeros} is
needed here. This stress test is a paper-level construction using an
external coloring input, not a new Lean theorem about the zeta
function or a claim about naturally occurring training tasks.

\subsection{Can the input distinguish the answer?}
For observation $O$ and target $q$, a deterministic decoder
exists exactly when $O(x)=O(y)$ implies $q(x)=q(y)$. This is
the finite analogue of \eqref{eq:predictive-fibers}. A chosen
probe set must hit every conflicting pair's set of
distinguishing probes. With linear readout the test is
$\ker O\subseteq\ker q$; over a finite field the rank of the
query on the old kernel counts the minimum repair
coordinates. One adversarial stale archive entry can defeat a
guarantee even if the same archive can sometimes be correct:
robustness requires trusted entries to hit all bad
completion supports.
\leanlink{SparseObservation.exact\_decoder\_iff}
\leanlink{SparseObservation.sparse\_decoder\_iff\_conflict\_cover}
\leanlink{QueryDescent.linear\_descent\_iff}
\leanlink{RepairRank.repair\_rank\_attained}
\leanlink{ArchiveRobustness.robust\_iff\_hits\_bad\_supports}

\subsection{Can the rollout retain the answer?}
Take the observation fibers above and require them to be invariant
under the actions and, where demanded,
compatible with a prescribed physical form. The later joint
budget theorem is the second exact minimum: among invariant
nondegenerate discarded spaces, one choice realizes the minimum
initial probes and persistent memory simultaneously. The
matched shears give, for $n\ge1$, the concrete $3n,2n$ versus $5n,4n$
separation even with identical marked predictions. This is not
a different penalty that could infer the physical form from
the forecast. It is a design decision about which structure the
state itself must represent. The detailed statement, sharp witness,
and sampling repair follow in the verified technical sections.
\leanlink{JointOptimum.joint\_optimum}
\leanlink{ShearCosts.uncoupled\_prices}
\leanlink{ShearCosts.coupled\_prices}

\paragraph{What still does not follow.}
An exact winding or connectedness obstruction need not improve
classification or optimization in a trained model. Geometry
still matters to noise margins and rates; the quotient
homeomorphism does not specify a distance. Exotic $\mathbb R^4$
and a homotopy four-sphere are different notions; a small
circle in the plane already supports the winding stress test.
No exotic latent structure is needed or inferred. A
forced-flow computability result or an exact plane-coloring
fact is an external input, not a universal learning theorem.
Whether any of these constructions improves training is an empirical question.

\appendix
\section{Exact costs of retaining a physical latent state}
Identical predictions can conceal different costs of preserving a
specified physical form. This section gives an exact budget criterion,
then exhibits two systems with identical public and marked outputs at
every horizon but different optimal budgets.

\subsection{An exact joint sensor and memory budget}
Let $V$ be finite dimensional over a field, $F_a$ a linear action
update, $e$ the required public readout, $m_a$ the outgoing mark,
and $o$ the initial observation. Write $F_w$ for the composition
along a finite word, including $F_\varnothing=I$, and put
\[
N=\{x:\forall w,\ eF_wx=0\ \land\ \forall a,\ m_a F_wx=0\},
\qquad
c(H,L)=\dim H-\dim(H\cap L).
\]
The learner may append $k$ linear coordinates to $e$ in its
persistent state and $s$ linear measurements to $o$ at start-up.
The initialization, update, and mark heads need not be linear.
After initialization, no further measurements arrive in this model.
The retained code must update and return its marks exactly for
every state and action.

\begin{theorem}[Two budgets, one discarded subspace]
The feasible pairs $(k,s)$ are exactly those for which some
action-invariant $L\subseteq N$ satisfies
\[
c(\ker e,L)\le k,\qquad c(\ker o,L)\le s.
\]
If the realized quotient must come from discarding a nondegenerate
subspace for a specified ambient symplectic form, require the
restriction of that form to $L$ to be nondegenerate as well.
If every $F_a$ preserves the ambient form, one admissible $L_*$ of
maximum dimension realizes both minima at once.
\end{theorem}
The lower bounds count directions in old observation fibers that
the new code must distinguish. The construction uses linear
refinements whose kernels are exactly the corresponding
intersections with $L$. Without the physical-form constraint, take
$L=N$. With it, an invariant nondegenerate $L$ splits off from its
symplectic orthogonal complement, on which the exact quotient is
realized. The form is required on that realized quotient; imposing
an unrelated symplectic structure on the code is a different
problem. The simultaneous minimum uses augmentation of invariant
nondegenerate subspaces, not simultaneous diagonalizability of the
action maps.
For the key augmentation step, let $P,Q$ be the form-orthogonal
projections onto two eligible discarded spaces $L,D$.
The operator $T=P+(I-P)Q(I-P)$ still commutes with every action,
is self-adjoint for the form, and has image in $N$. Its stabilized
image is nondegenerate and contains both $L$ and
$D\cap L^\perp$. The dimension formula then gives an eligible
extension of $L$ with dimension at least $\dim D$.
Start from a space that minimizes the probe count and extend it
to maximum dimension. Enlarging its discarded space cannot
increase the probe count, so the resulting space also minimizes
memory.
\proofref{MarkedInitialization.design\_iff}
\proofref{MarkedInitialization.ordinary\_cost\_iff}
\proofref{PhysicalProjection.realized\_projection}
\proofref{JointOptimum.augment}
\proofref{JointOptimum.joint\_optimum}
\proofref{SensorCost.budget\_iff\_rank}
\proofref{WordDepth.finite\_depth}

The exact sensor problem can be written as a rank minimization over
the invariant projections described by the chart of admissible maximum discarded spaces.
For a projection $Q$ onto such a space, the probe cost is the rank
of $(I-Q)$ restricted to $\ker o$. This is a characterization, not a
claim that the rank problem is efficiently solvable.
The all-future kernel is reached by a descending
finite-dimensional intersection over word length: equality of
consecutive kernels implies stationarity, and after at most
$\dim\ker e$ strict reductions no additional word can shrink it.
This is a stabilization bound. It yields an algorithm when the action
set is finite (or each stage is otherwise given by finitely many
maps) and field arithmetic is effective; for an infinite action set
each stage intersects over all actions and we claim only that the
chain stabilizes.

The converse is constructive. For any affine family of
finite-dimensional linear maps $C-P(t):B\to W$ with $P$ linear in
$t\in T$, the formalization builds a system of commuting
symplectic action updates and an initial observation whose probe
threshold is exactly $\min_t\operatorname{rank}(C-P(t))$ at
minimum memory. This identifies the remaining optimization
without claiming a complexity class or a practical solver.
\proofref{AffineSensor.preserves}
\proofref{AffineSensor.commute}
\proofref{AffineSensor.affine\_rank\_iff}

\subsection{Matched predictions, different exact costs}
Fix $n\ge1$ and write $q_i,p_i\in K^n$ for three canonical position
and momentum pairs. (For $n=0$ every price below is zero and the
coupled kernel is trivially nondegenerate, so the separation needs
$n\ge1$.) The two maps keep all $p_i$ fixed and update the positions by
\[
(q_1,q_2,q_3)\mapsto
(q_1+p_1+p_2,\ q_2+p_1+c p_3,\ q_3+c p_2),
\qquad c\in\{0,1\}.
\]
The increment matrix in the momentum variables is symmetric,
so these are symplectic shears. The public readout is $q_1$, the
mark is $p_2$, and the coarse initial sensor is $(q_1,p_1+p_2)$, equivalently the first two public position samples.
At every horizon and every common initial state the two systems
produce identical public and marked outputs. In ordinary exact
prediction they also have identical costs. Nevertheless, their
budgets for exact retention of the physical form differ:
\[
\begin{array}{l|cc}
\text{model and restriction}&\text{extra memory}&\text{extra probes}\\\hline
\text{ordinary, either shear}&2n&n\\
\text{physical form, uncoupled }(c=0)&3n&2n\\
\text{physical form, coupled }(c=1)&5n&4n
\end{array}
\]
Each row states necessary and jointly sufficient minima. For
$c=1$ the candidate discarded directions fail the nondegeneracy
or invariance requirement unless the discarded space is zero.
Thus even the full marked prediction law does not identify the
cost of exact structure-preserving reduction. Over $\mathbb R$,
these shears are the sampled flows of quadratic Hamiltonians
depending only on $p$; the Lean result is about the linear
updates and their forms, not a formalized smooth-flow theorem.
\proofref{ShearGeometry.move\_preserves}
\proofref{ShearGeometry.identical\_behavior}
\proofref{ShearCosts.ordinary\_prices}
\proofref{ShearCosts.uncoupled\_prices}
\proofref{ShearCosts.coupled\_prices}

\paragraph{Where the lower bound stops.}
The coupled shear does admit a smaller exact code whose update
preserves a nondegenerate form on the code. Its kernel is
degenerate for the \emph{original} physical form. Thus the larger
bound cannot follow merely from requiring a symplectic predictor.
Over the reals the two cost rectangles also hold for locally exact
differentiable designs at the fixed point, provided the differential
kernel is required to be regular for the physical form. This is not
a lower bound for unrestricted nonlinear encoders.
\proofref{ShearBoundary.latent\_symplectic}
\proofref{ShearBoundary.exact\_smaller\_factor}
\proofref{ShearBoundary.degenerate\_physical\_kernel}
\proofref{ShearBoundary.local\_shear\_prices}

\paragraph{A sharp sampling repair.}
In the coupled shear, give a decoder the entire first-two-position
history and even the conserved energy. Suppose it may also see
$q_3$ at times in a specified set $S\subseteq\mathbb N$.
If there exists $a\ne -a$ in the position space, exact recovery of
the mark is possible if and only if the schedule contains two
different time values when cast into the field. For sufficiency,
the slope of the third position between those times is $p_2$.
For necessity, a pair of opposite hidden marks agrees on the
observed history, the conserved energy, and all extra samples
whenever the schedule has at most one such time value. The
impossibility holds for arbitrary decoders, not just linear ones.
\proofref{TemporalRepair.complete\_history\_iff}
\proofref{TemporalRepair.schedule\_iff}

\paragraph{Why a winding test is necessary, not sufficient.}
For the continuous lifts of torus maps used in the formalization,
the winding matrix composes multiplicatively. If two such lifts
have different winding matrices, some input and circle coordinate
disagree by half a turn. In particular a uniform error strictly
below half a turn cannot bridge different winding matrices. A
winding test alone is not a decoding test: equality of winding
matrices says nothing about whether a target is constant on the
actual encoder fibers.
\proofref{PhaseWinding.Lift.comp\_winding}
\proofref{PhaseWinding.Lift.antipode}

\paragraph{What this adds to prior art.}
Classical lumpability~\cite{kemeny1976finite}
asks for a closed coarse process; it does not price the retention
of an ambient alternating form.
Symplectic Galerkin reduction~\cite{peng2016symplectic}
uses a symplectic reduced space; our statements concern exact
task-marked closure and simultaneous sensor and memory budgets.
LeHami's no-merging guarantee~\cite{yalovetzky2026lehami}
for distinct initialized latents is compatible with the obstruction:
an invertible rollout can maintain only distinctions that
survived initialization. The matched-shear gap is a theorem about
this exact observation and reduction model, not a measured
performance gain or an impossibility for all Hamiltonian JEPAs.

\section{The deterministic quotient and a binary stochastic obstruction}
\subsection{A canonical shape from the future task}
Fix continuous action maps $F_a:X\to X$ and a continuous readout
$r:X\to Y$. Declare two states equivalent when
$r(F_wx)=r(F_wy)$ for every finite action word $w$, including the
empty word. Endow the classes with the quotient topology. Updates
$[x]\mapsto[F_ax]$ and readout $[x]\mapsto r(x)$ are well defined
and continuous, and preserve every future output. This is the
deterministic (point-mass) Markov case. It is a construction from
the prediction task, not a prescribed geometry.

Any representation with exact action updates and exact readout
can identify only states with the same future. If the learned
encoder is a quotient map onto its latent space, that space has a
unique continuous comparison map to the future-behavior quotient.
Thus the quotient gives the coarsest exact predictive distinction,
while an encoder can carry more distinctions than it needs.
This does not assert that arbitrary neural encoders are quotient
maps or that every stochastic chain has this deterministic
quotient.
\proofref{PredictiveQuotient.encode\_eq\_iff}
\proofref{PredictiveQuotient.exact\_future}
\proofref{PredictiveQuotient.competing\_fibers}
\proofref{PredictiveQuotient.continuous\_advance}
\proofref{PredictiveQuotient.continuous\_observe}
\proofref{PredictiveQuotient.compares\_continuously}

\subsection{When a disconnected latent must lose a forecast}
If a continuous encoder maps a connected set of inputs into a
totally disconnected latent, its image is a singleton. No decoder,
even a discontinuous one, can therefore recover any target that
takes two different values on those inputs. Conversely, exact
recovery of a nonconstant target forces the reachable latent image
to contain a non-singleton connected set.

This obstruction reaches stochastic predictions. In a two-state
Markov chain, let $p\in[0,1]$ be the current belief that the chain is
in state $1$. Let $a$ and $b$ be its probabilities to move to $1$
from $0$ and $1$, respectively. The next belief is
$(1-p)a+pb$, a continuous map of the interval into itself.
When $a\ne b$, any continuous exact encoder of these beliefs needs
a nontrivial connected image. A finite code with its discrete
topology cannot suffice, no matter how the decoder is designed.
The interval itself, with ordinary Euclidean geometry, is an
exact latent for this example. So the theorem excludes a
specific loss of topology, not geometry as a whole. Finite
fully observed chains may use discrete state spaces, and
unrestricted discontinuous codes are outside this obstruction.
\proofref{DisconnectedPrediction.no\_exact\_forecast}
\proofref{DisconnectedPrediction.reachable\_connected\_shape}
\proofref{DisconnectedPrediction.belief\_step\_continuous}
\proofref{DisconnectedPrediction.belief\_step\_valid}
\proofref{DisconnectedPrediction.no\_disconnected\_binary\_markov}

\section{What observations and dynamics can hide}
The obstruction is not that an embedding must preserve all geometry.
It is that an embedding cannot identify two histories and still
answer a question on which those histories disagree. Topology is
relevant when the question is indexed by a loop, a path, a
homotopy class or a family of calibrated relations.
The results below distinguish observation, representation and
transport. Knowing one of them does not prove the other two.
The next sections test these three requirements separately. A method that
cannot distinguish two observations cannot repair that failure by changing
its rollout; a method that does distinguish them can still lose the distinction
when it compresses the state.

\begin{center}
\small
\begin{tabular}{@{}>{\raggedright\arraybackslash}p{.26\linewidth}>{\raggedright\arraybackslash}p{.66\linewidth}@{}}
\toprule
What is tested & What the proof decides \\
\midrule
Observation & Whether a decoder is possible at all, even before choosing a model. \\
Trajectory law & Whether exact latent dynamics can hide a different physical answer. \\
Homotopy and relations & Which families may share a class, or which linear queries descend. \\
Marked arithmetic & Whether an imposed finite prime-coordinate code is identifiable and quantitatively separated. \\
State and time & Whether a compressed update retains marks, and what separation an accurate forecast requires. \\
Scored paths & How a uniform budget depends on the declared path constraints, and when greedy segmentation is valid. \\
\bottomrule
\end{tabular}
\end{center}

\section{Observation first}
\subsection{Exact decodability and sparse probes}
\begin{theorem}[Observation fibers]
Let $o:X\to O$ be the observation and $f:X\to T$ the target,
with a fallback element of $T$. An exact decoder $d:O\to T$
exists iff $o(x)=o(y)$ implies $f(x)=f(y)$ for all $x,y$.
If $o$ is the tuple of a selected finite set of probes, this is
equivalently the condition that every pair with different targets
differs on at least one selected probe.
\end{theorem}
\proofref{SparseObservation.exact\_decoder\_iff}
\proofref{SparseObservation.sparse\_decoder\_iff\_conflict\_cover}

At an equal initialization, deterministic time-dependent updates see
equal states whenever their observation prefixes agree. Even an
exact update does not convert an unavailable observation into
evidence. The following complementary bound concerns a particular
update, not an optimizer claim. For $s_{j+1}=\mu s_j+(1-\mu)u_j$,
a shared initial state and inputs differing only at step zero
give the exact state difference
\[
             (1-\mu)\mu^k\,(u_0-v_0)
\]
at step $k+1$. The linear update formula is proved; claiming it
describes a particular trained model would require more assumptions.
\proofref{SparseObservation.run\_eq\_of\_observed\_prefix}
\proofref{SparseObservation.ema\_single\_pulse}

\subsection{What an archive can safely supply}
\begin{theorem}[Trust and erasures]
Fix a finite archived report, live constraints, a target value,
and trusted archive positions. A history is admissible under at
most $e$ errors iff it agrees with the archive after erasing
at most $e$ untrusted positions. All admissible histories give
the target value iff the trusted set hits the disagreement
support of every live-compatible wrong-answer history with
at most $e$ disagreements. If exact reports already fix the
target, the unique least trust set for one error consists of
positions whose singleton erasure admits a wrong answer.
\end{theorem}
\proofref{ArchiveRobustness.possible\_iff\_erasure}
\proofref{ArchiveRobustness.robust\_iff\_hits\_bad\_supports}
\proofref{ArchiveRobustness.least\_trusted\_one\_error}

For finite, compatible component labels, the possible-label count of
known active vertices is a lower bound on the actual true-label
count. The upper bound is the count with known labels plus the
number of unknown candidates. Clipping the two endpoints at the cap
preserves the inequalities; coincident clipped endpoints certify
the count. The hypotheses say exactly how the label maps factor
on known vertices. Identifying those labels with a particular graph
connectivity implementation is not asserted by this theorem.
\proofref{VisibilityInterval.visible\_component\_bracket}
\proofref{VisibilityInterval.certified\_clipped\_component\_count}

\section{A blind spot even for exact latent dynamics}
\begin{theorem}[Identical finite trajectory laws, different answers]
Let the physical state be $(x,y)\in\{0,1\}^2$, with its four
states equally weighted. An action $a$ updates both coordinates
by XOR with $a$. Both $E_1(x,y)=x$ and $E_2(x,y)=y$ are
nonconstant and commute with the same bit predictor. For every
fixed finite action word, the lists of complete encoded traces
are permutations of one another, with multiplicity. From the
first trace one can decode the initial $x$ exactly. No decoder
from the second trace can do so.
\end{theorem}
\proofref{LatentProcessAlias.trace\_eq\_predicted}
\proofref{LatentProcessAlias.finite\_matched\_law}
\proofref{LatentProcessAlias.finite\_encoders\_nonconstant}
\proofref{LatentProcessAlias.finite\_good\_target\_exact}
\proofref{LatentProcessAlias.finite\_alias\_target\_impossible}

The formal obstruction is general: when an encoder commutes with
the predictor, a transformation within its fibers leaves every
trace fixed. If that transformation changes the requested target
on a witness, the target cannot factor through the trace. In the
specific binary model the deck pair has opposite targets $-1$ and
$1$ and gets the same real prediction $d$. Its pair-average
squared loss is exactly $1+d^2$. This is a statement about
the information in the input to the decoder. It does not rule
out extra observations or a differently specified query.
\proofref{LatentProcessAlias.deck\_blocks\_exact\_trace\_decoder}
\proofref{LatentProcessAlias.finite\_alias\_pair\_risk}

\section{What a topology-preserving claim must preserve}
\subsection{The homotopy loss certificate}
Each family is a continuous map from a common parameter space $A$
into a decoder domain. A query edge presents two target maps
from $A$ with different free homotopy classes; the two endpoints
are scored using a shared continuous head for that edge.
A palette code requires two families assigned the same symbol
to be freely homotopic in the decoder domain.

\begin{theorem}[Palette feasibility and sharp cost bounds]
Among retained families, passing every scored homotopy query
requires a proper coloring of the retained conflict graph.
Conversely a proper coloring with symbols in a discrete space
$K$ realizes all retained targets in $K\times A$.
For unit-sphere-valued targets and predictions, let $l_v\ge0$
be a uniform upper bound on family $v$'s squared chord losses
and let $w_v\ge0$. Every admissible system yields a deletion
set $U$ leaving a proper coloring with
$4\sum_{v\in U}w_v\le\sum_v w_v l_v$.
Conversely every such deletion and proper coloring give
admissible bounds with equality in this equation.
\end{theorem}
\proofref{Capacity.capacity\_iff}
\proofref{Capacity.cost\_lower}
\proofref{Capacity.cost\_upper}

The threshold uses the fact that normalized straight interpolation
between unit maps is available when squared chord distance
is everywhere strictly below four. These are unconstrained
continuous heads with a separate head per query; the constructive
domain contains $K\times A$. The palette is not a dimension
or parameter budget.
\proofref{Capacity.chord\_homotopic}

\subsection{Descent of relations rather than a visible cycle count}
\begin{theorem}[Linear descent and finite witnesses]
Over a field, let $E:V\to W$ and $P:V\to T$ be linear maps.
There is a linear $D:W\to T$ with $D E=P$ iff
$\ker E\subseteq\ker P$. Equivalently, given indexed observed
vectors $w_i$ and requested vectors $p_i$, a linear decoder
with $D w_i=p_i$ exists iff every finitely supported relation
$\sum_i c_iw_i=0$ implies $\sum_i c_ip_i=0$.
If $w_3=w_1+w_2$ but $p_3\ne p_1+p_2$, these three measurements
already witness failure.
\end{theorem}
\proofref{QueryDescent.linear\_descent\_iff}
\proofref{QueryDescent.finite\_relations\_iff}
\proofref{QueryDescent.three\_loop\_witness}

The field condition cannot be silently carried over to integral
winding. Across $x\mapsto mx$ on $\mathbb Z$, recovering
$\ell x$ by an additive head is possible exactly when
$m\mid\ell$. Doubling has trivial kernel and still cannot
recover unit winding by such a head. Thus the object to
audit is the specified map and its coefficient system.
In a topology application the user supplies the loop classes
and the relevant linear maps; the statements here do not
construct a homology pipeline from samples.
\proofref{QueryDescent.integer\_winding\_descent\_iff}
\proofref{QueryDescent.integer\_injective\_but\_no\_descent}

\begin{theorem}[Minimum topology-query repair]
Let $T$ be finite-dimensional and set
$r=\dim_K P(\ker E)$ in the preceding linear model. An exact
linear side channel requires at least $r$ coordinates, even
with an arbitrary decoder, and $r$ coordinates suffice with a
linear decoder. If $K$ is a finite field of size $q$, any finite
side alphabet, even with unrestricted encoding and decoding,
requires at least $q^r$ values. The linear construction attains
that alphabet size.
\end{theorem}
\proofref{RepairRank.coordinate\_repair\_rank\_lower}
\proofref{RepairRank.repair\_rank\_attained}
\proofref{RepairRank.finite\_repair\_alphabet\_lower}

The sizing rule starts with the required invariant and constructs
its auxiliary coordinates, rather than looking for that invariant
after an arbitrary latent vector already exists. Its dimension is
the missing rank for a supplied linear query, not the covering
dimension or the smallest Euclidean embedding of an arbitrary space.

\subsection{Finite blocks can miss a global loop}
For a supplied exact edge-list partition, the sum of integer
edge losses equals the sum over its blocks. But block-local
success is not globally complete. In the checked $K_{2,4}$
example, the two disjoint quadrilaterals cover every edge once,
both with zero signed sum. A third closed quadrilateral that
crosses the original blocks has nonzero signed sum. Thus even
a complete edge partition need not contain enough tested
loops to certify every remaining loop.
\proofref{EdgeBlocks.edge\_partition\_loss}
\proofref{EdgeBlocks.disjoint\_coverage}
\proofref{EdgeBlocks.block\_holonomy\_not\_global}

\section{Prime identity as an imposed code}
\begin{theorem}[Marked integral periods]
Let $P$ be a finite set of natural primes and $n=(n_p)_{p\in P}$
nonnegative integers. Put
\[
 N(n)=\prod_{p\in P}p^{n_p},\qquad
 L(n)=\sum_{p\in P}n_p\log p .
\]
The exponent of $p$ in $N(n)$ is $n_p$, and $L(n)=\log N(n)$.
Equal periods imply equal marked counts, and conversely.
A signed integral log sum vanishes iff all its marked coefficients
vanish. For unequal nonnegative words with every count at most
$B$, the absolute period separation is at least
$1/\prod_{p\in P}p^B$.
\end{theorem}
\proofref{PrimePeriods.prime\_product\_exponent}
\proofref{PrimePeriods.log\_period\_eq\_log\_product}
\proofref{PrimePeriods.equal\_log\_period\_iff}
\proofref{PrimePeriods.signed\_log\_zero\_iff}
\proofref{PrimePeriods.bounded\_period\_gap}

This is an intentionally marked algebraic readout. A Betti number
is only a rank and does not supply a prime label. A geometric
filtration realizing such markings and an analytic zeta identity
are separate questions, not claimed as formal theorems here.
The proved gap controls distinction of finite integral codewords;
it does not assert a stable scalar representation at unbounded
precision demand.

\section{What an update can compress}
\subsection{Exact marked state reduction}
\begin{theorem}[The correct equivalence relation for a marked update]
Let $T_a$ be a deterministic action on states and $m_a$
its emitted mark. For a fixed coding function $q$ (a set map;
no topology is used), an exact
successor and exact mark on the codes exist iff
\[
 q(x)=q(y)\ \Longrightarrow\ 
 q(T_ax)=q(T_ay)\quad\text{and}\quad m_a(x)=m_a(y)
 \quad\text{for each }a.
\]
The quotient recovers the entire ordered mark sequence. An exact
unmarked quotient can fail the marked condition, even for the
one-block quotient of a two-state XOR system.
\end{theorem}
\proofref{MarkedLumping.exact\_marked\_lump\_iff}
\proofref{MarkedLumping.exact\_marked\_lump\_preserves\_trace}
\proofref{MarkedLumping.unsigned\_lump\_misses\_mark}

There are $2^H$ Boolean words of length $H$. At positive length
there are equally many words of each parity, and a running
two-state XOR computes parity exactly. An exact predictor
that receives only a final code needs at least two possible
codes for this query. This result concerns deterministic marked
compression and is not a claim about strong lumpability of an
estimated stochastic process.
\proofref{MarkedLumping.word\_history\_count}
\proofref{MarkedLumping.parity\_exactly\_balanced}
\proofref{MarkedLumping.parity\_requires\_two\_codes}

\subsection{Binary dynamics is not a finite-history capacity guarantee}
Every orbit of an autonomous deterministic function on a finite
state set repeats within $|S|$ transitions and then has a positive
period. If a Boolean observation of that system realizes every
history of length $H$, then $|S|\ge2^H$. In contrast, the
left shift on infinite binary streams realizes every prescribed
finite word. These checked statements separate a finite register
from unbounded symbolic input; they neither construct a geometric
attractor nor claim that learned latents are chaotic.
\proofref{BinaryDynamics.eventual\_periodic}
\proofref{BinaryDynamics.finite\_history\_capacity}
\proofref{BinaryDynamics.binary\_shift\_all\_histories}

\subsection{The finite-horizon cost of separating futures}
\begin{theorem}[Forecast separation]
Let an update $F$ and scalar readout $g$ have Lipschitz
constants $A$ and $L$. If $g(F^t(z))$ approximates $1$ and
$g(F^t(z'))$ approximates $-1$, each within $\varepsilon$, then
\[
     2(1-\varepsilon)\le L A^t d(z,z').
\]
If every binary word of length $H$ is predicted to uniform
error below one at all its output positions, its initial
codes are injective.
\end{theorem}
\proofref{SymbolicPacking.opposite\_forecast\_separation}
\proofref{SymbolicPacking.words\_injective}

For the checked ternary test points $3^{-H}$ and $2\,3^{-H}$,
an additional $K$-Lipschitz input encoder yields the explicit
bound $2(1-\varepsilon)\le KL A^{H-1}/3^H$. Separate
endpoint lemmas verify that after $t$ steps of the specified
scalar map the points $3^{-(t+1)}$ and $2\,3^{-(t+1)}$
reach $1/3$ and $2/3$, respectively. These are checked
finite-time identities; no general attractor classification
or dimension theorem for trained latents follows.
\proofref{SymbolicPacking.cantor\_gap\_forecast}
\proofref{SymbolicPacking.cantor\_endpoints}

\section{Two checked minima}
\subsection{Uniform slack}
For a finite list of declared constraints $(r_p,c_p,m_p)$
with $m_p$ a positive integer, the smallest nonnegative
$s$ satisfying all $r_p\le c_p+m_ps$ is
\[
     \max\bigl(\{0\}\cup
        \{(r_p-c_p)/m_p : p\text{ is declared}\}\bigr).
\]
There is a separate checked cut reduction: with nonnegative
edge weights, if every edge between distinct labels costs
at least $\delta$, every path between distinct labels costs
at least $\delta$. If every direct pair can be a path,
the two conditions are equivalent. The first theorem works
on the declared path data; it does not infer that set of
paths from a learned graph or certify a solver's runtime.
\proofref{PathSlack.threshold\_iff}
\proofref{PathSlack.complete\_cut\_iff}

\subsection{Farthest-safe segmentation under hereditary feasibility}
Take a bounded integer line of candidate endpoints. Suppose
that moving a valid link's start later preserves validity
while the new start remains before its end. Suppose each
designated farthest-safe successor is valid and maximal
(or stays at the current point if none exists).
Repeated farthest-safe jumps reach the terminal vertex
in at most as many jumps as any feasible strictly progressing
route. A separate metric theorem verifies hereditary strict
thresholds for
\[
 C_j-C_i+d(x_i,x_j)+e_i+e_j
\]
when each increment of $C$ dominates the observed adjacent
distance plus the absolute change of endpoint error allowance.
The geometric interpretation of the score is not part of
this Lean result.
\proofref{SafeSegmentation.strict\_safety\_hereditary}
\proofref{SafeSegmentation.greedy\_optimal}

\section{From indexed motion to dimensions}
\subsection{Same scatter, different ordered topology}
In the checked seven-vertex example, doubling the cyclic
index permutes the unlabelled support. The resulting two ordered
chains have signed displacements $7$ and $14$. Signed
displacement is invariant under the defined relation generated
by cancellation, concatenation and admissible triangle fills,
so the chains are not equivalent. The calculation tests the
effect of tracking order; it is not a result about learning
lattices from a point cloud.
\proofref{MarkedWinding.same\_unlabelled\_support}
\proofref{MarkedWinding.integral\_invariant}
\proofref{MarkedWinding.separate}

\subsection{When moving points preserve a verified conflict graph}
Supply a common index set and an integer-valued symmetric distance
satisfying the triangle inequality. Let each indexed point move
by at most $\epsilon$. In the reference graph an edge has distance
$r$; every nonedge differs from $r$ by at least $g$.
If $2\epsilon\le\tau<g-2\epsilon$, declare a moved edge
whenever its distance lies in $[r-\tau,r+\tau]$.
The resulting indexed edge relation is exactly the reference
edge relation. The conclusion permits correlated displacements.
When this relation is also an independently verified conflict graph,
the capacity theorem applies to the same conflicts in each frame.
We do not prove that self-supervision finds a lattice, that a
rounded square grid has the exact Euclidean unit-distance edges,
or the separately reported lower bound for coloring the plane.
\proofref{MovingScatter.displacement\_interval}
\proofref{MovingScatter.moving\_points}

\subsection{Euler characteristic from discrete angle counts}
For a supplied triangular incidence ledger, let $d_v$ be the
number of corners at vertex $v$, measured in equilateral
angle units of $\pi/3$. The checked closed identity is
$\sum_v(6-d_v)=6(V-E+F)$ assuming
$\sum_vd_v=3F$ and $3F=2E$. With boundary vertices, replace
their baseline of six by three. The checked identity then
uses $3F=2E_i+E_b$ and $E_b=V_b$. This is the combinatorial
angle-defect calculation under those premises, not a formal
proof of the smooth Gauss--Bonnet theorem. Euler characteristic
does not mean the chromatic number of a unit-distance graph.
\proofref{AngleDefect.closed\_surface}
\proofref{AngleDefect.surface\_with\_boundary}

\subsection{Building latent coordinates from a chain complex}
Start with linear maps $C_{+}\xrightarrow{d_+} C\xrightarrow{d_-} C_{-}$
over a field, with $C$ finite dimensional and $d_-d_+=0$.
The latent object is now specified by its equivalence relation:
cycles differing by a boundary represent the same state. For
$H=\ker d_-/\operatorname{im}d_+$ the checked formula is
\[
\beta=\dim H=\dim C-\operatorname{rank}d_-
                      -\operatorname{rank}d_+.
\]
There is a linear equivalence $H\simeq K^\beta$, noncanonical
without a basis. No exact linear encoder and decoder for all classes
can use fewer than $\beta$ coordinates. A linear query of cycles can
use these coordinates precisely when it annihilates the boundaries.
This constructs a latent representation for a supplied complex;
it does not infer the complex or its dimension from an arbitrary
point cloud.
\proofref{TopologyCoordinates.homology\_finrank\_sub}
\proofref{TopologyCoordinates.homology\_has\_coordinates}
\proofref{TopologyCoordinates.faithful\_homology\_coordinate\_lower\_bound}
\proofref{TopologyCoordinates.cycle\_query\_descends\_iff}

\section{Verdict: the predictive shape is not optional}
The rotor explains why this structure can go unnoticed: perfect prediction
of the observed process does not imply that the observations distinguish the
answers a downstream task needs. The Markov construction tells us exactly
which distinctions an exact representation must retain. When the state
set is compact, the realization is continuous with exact fibers (equal codes
exactly when the declared future signatures agree, which is minimality), and
the latent and readout spaces are Hausdorff, it also tells
us what survives every change of coordinates: the topology of the reachable
predictive states. The space comes with its test readouts and partial
updates; a homeomorphism of bare spaces alone does not determine either.

The resulting design rule is to specify the tests before designing the
bottleneck. If those tests distinguish homotopy classes, merging the classes
can incur a sharp loss even when the rollout is exact on its training target.
If the tests do not distinguish them, adding a topological penalty does not
by itself create a reason to retain them. Geometry still governs margins,
conditioning, and robustness. The sufficiency in the title is about exact
prediction for the declared tests, not a replacement for geometry or a
guarantee of better training.

\section*{Verification boundary}
The ancillary file \texttt{anc/proof-markers.md} resolves each proof marker [P1], [P2], and so on to the exact Lean declaration. A marker locates the checked claim or a named supporting lemma; where a marker sits beside prose that also uses external inputs, only the stated Lean declaration is claimed as checked. Checking the proofs requires the pinned toolchains (Lean 4.7.0 and Lean 4.36.0) and the pinned Mathlib commit listed in \texttt{anc/README.md}; other versions are not claimed to work. The row compiler, reachable-space comparison, finite
M\"obius decoder, and measurement-error certificate are checked in Lean.
The von Koch estimate is an explicit external hypothesis of the transfer
theorem. The no-five-coloring theorem and the argument-principle winding of the stress
test are external inputs, not derived here. No claim about a trained model,
optimization, or an empirical gain is treated as a theorem.

\section*{Author contributions}
Teerth Sharma developed the topology and JEPA results.
Aman Bhardwaj carried out the formal verification in Lean.

\end{document}